\pdfoutput=1
\documentclass[11pt]{article}
\usepackage[margin=1in]{geometry}
\usepackage[utf8]{inputenc}
\usepackage[T1]{fontenc}
\usepackage{lmodern}
\usepackage{microtype}
\usepackage{cite}
\usepackage{amsmath,amssymb,amsfonts}
\usepackage{array}
\usepackage{textcomp}
\usepackage{url}
\usepackage{graphicx}
\usepackage{xcolor}
\usepackage{makecell}
\usepackage{booktabs}
\usepackage[font=small,labelfont=bf]{caption}
\usepackage{subcaption}
\usepackage{siunitx}
\usepackage{authblk}
\usepackage[hidelinks]{hyperref}
\DeclareMathAlphabet\mbc{OMS}{cmsy}{b}{n}
\def\tX{{\mbc X}}

\def\tY{{\mbc Y}}

\def\tF{{\mbc F}}

\newcommand{\reff}{r_{\mathrm{eff}}}
\newcommand{\reffbar}{\bar{r}_{\mathrm{eff}}}

\title{Depth- and Rank-Selective Multilinear Transformation Layers for Compact CNNs%
\thanks{Paper accepted to appear in the proceedings of the Annual Asilomar Conference on Signals, Systems, and Computers. \textcopyright\ 2026 IEEE. Personal use of this material is permitted. Permission from IEEE must be obtained for all other uses, in any current or future media, including reprinting/republishing this material for advertising or promotional purposes, creating new collective works, for resale or redistribution to servers or lists, or reuse of any copyrighted component of this work in other works.}}

\author[1]{Van Tien Nguyen}
\author[2]{Mayur Dhanaraj\thanks{Work was done prior to joining Amazon.}}
\author[1]{Panagiotis Markopoulos}
\affil[1]{The University of Texas at San Antonio, San Antonio, TX, USA\protect\\
\texttt{\{tien.nguyen, panagiotis.markopoulos\}@utsa.edu}}
\affil[2]{Amazon, Arlington, VA, USA\protect\\
\texttt{mayur.dhanaraj1994@gmail.com}}
\date{}

\begin{document}

\maketitle

\begin{abstract}
Convolutional Neural Networks (CNNs) have become indispensable in modern computer
vision, yet their deeper layers are often heavily overparameterized and computationally
inefficient. We present \textit{Multilinear Transformation Layers (MTLs)}, a simple and
effective alternative that replaces select convolutional layers with global multilinear
transformations applied directly on activation tensors. By shifting from kernel-level
factorization to activation-level projections, MTLs retain expressivity while offering
substantial reductions in parameters and multiply-accumulate (MAC) operations. We
introduce two complementary strategies: \textbf{D-MTL} (Depth-selective MTL), which
replaces the $T$ deepest convolutional layers, and \textbf{Rk-MTL} (Rank-selective
MTL), which replaces layers whose normalized effective rank falls below a threshold
$\tau$. Both variants are fully differentiable and end-to-end trainable. Empirical
studies on ResNet-50 (ImageNet-1K), ResNet-101 (CIFAR-10), and YOLOv11x (DOTA-v1)
demonstrate consistent parameter reductions while matching or improving accuracy. On
ImageNet-1K, D-MTL achieves up to 29\% fewer parameters within 1.5~pp of baseline
Top-1 accuracy, outperforming LR by 4--6~pp; Rk-MTL delivers up to 41.7\% latency
reduction in well-calibrated settings. On CIFAR-10, D-MTL reduces parameters by up to
30\% while matching or surpassing accuracy. On DOTA-v1, D-MTL cuts parameters by up
to 20\% with commensurate MAC and latency reductions. In well-calibrated
configurations, both variants consistently outperform prior tensor-based methods.
\end{abstract}


\section{Introduction}
\label{sec:intro}

Convolutional Neural Networks (CNNs) have become the workhorse of modern computer vision.
From foundational image recognition systems~\cite{lecun1990handwritten,krizhevsky2017imagenet}
to state-of-the-art image classification~\cite{tan2019efficientnet,huang2017densely}
and object detection~\cite{redmon2018yolov3,lin2017focal,tan2020efficientdet,howard2017mobilenets},
CNNs underpin a remarkably broad range of applications. Yet this success comes at a
cost: the same depth that makes CNNs expressive also makes them
over-parameterized~\cite{zhang2017understanding,denil2013predicting,neyshabur2018towards}.
Redundant capacity wastes storage and energy, raises the risk of overfitting when
labeled data is scarce, and makes deployment on resource-constrained hardware a
persistent engineering challenge~\cite{howard2017mobilenets,tan2019mnasnet,sharma2021convolutional}.

A natural response is to \emph{compress} a trained network---through pruning,
quantization, or knowledge distillation---or to \emph{compact} the architecture from
the start by replacing expensive building blocks with leaner alternatives. Compression
is practical and widely used, but it is fundamentally bounded by the structure of the
original network. Compaction, by contrast, avoids redundancy by design, which tends to
yield better generalization especially under limited data. The central question we
address is: \emph{which specific building block, and which layers, should be replaced?}

Two complementary observations together point toward an answer. First, as depth
increases in a CNN, spatial resolution decreases, channel dimensionality grows, and
spatial locality becomes progressively less
critical~\cite{lecun2015deep,zeiler2014visualizing}. Second, the weight tensors of
deeper layers tend to exhibit low effective
rank~\cite{sedghi2019singular,roy2007effective}: their representational capacity is
already confined to a low-dimensional subspace. Together, these suggest that the deepest
convolutional layers are the natural candidates for compact replacement.

\textbf{Contributions.} We introduce \emph{Multilinear Transformation Layers (MTLs)},
a fully differentiable, drop-in replacement for convolutions that applies three learned
factor matrices---one per tensor mode---directly on activation tensors, eliminating
spatial kernel dependence entirely. \textbf{D-MTL} (Depth-selective MTL) replaces the
final $T$ convolutional layers via a single hyperparameter before training begins, while
\textbf{Rk-MTL} (Rank-selective MTL) targets layers whose normalized effective rank
falls below a threshold $\tau$---identified by a one-time SVD pass---and retrains the
resulting hybrid from scratch. Experiments validate the approach across three benchmarks:
on ImageNet-1K, D-MTL achieves up to 29\% fewer parameters within 1.5~pp of baseline
accuracy, outperforming LR~\cite{tai2016convolutional} by 4--6~pp; Rk-MTL
($\tau{=}0.88$) delivers up to 41.7\% latency reduction. On CIFAR-10, D-MTL reduces
parameters by up to 30\% while \emph{improving} accuracy; on DOTA-v1, it cuts
parameters by up to 20\% with commensurate MAC and latency reductions. In
well-calibrated settings, both methods consistently outperform prior tensor-based
approaches~\cite{tran2018improving,tai2016convolutional}.

\section{Related Work}
\label{sec:related_work}

\paragraph{Post-training compression}
Pruning eliminates redundant weights or
filters~\cite{molchanov2017pruning,he2023structured}. The Lottery Ticket
Hypothesis~\cite{frankle2019lottery} showed sparse subnetworks can match dense
counterparts. Quantization~\cite{gholami2021survey} reduces numerical precision, and
Knowledge Distillation~\cite{hinton2015distilling} transfers knowledge from a large
teacher to a smaller student. These approaches are bounded by the original network's
structure.

\paragraph{Pre-training compaction}
MobileNet~\cite{howard2017mobilenets} and EfficientNet~\cite{tan2019efficientnet}
redesign convolutional blocks for efficiency; NAS~\cite{elsken2019neural} automates
efficient architecture search. Many such architectures still rely on convolutional
kernels that dominate parameter counts in deeper layers.

\paragraph{Tensor-based compaction}
Low-rank and CP-inspired decompositions factorize convolutional
filters~\cite{tai2016convolutional} and evolved into multilinear filter
mappings~\cite{tran2018improving}. Tucker decomposition compresses full
layers~\cite{kim2016compression} and inspired Tensor Contraction
Layers~\cite{kossaifi2017tensor}. Tensor Train~\cite{novikov2015tensorizing,garipov2016ultimate}
and Tensor Ring~\cite{wang2018tensor} achieve high compression but can impose
sequential dependencies. In contrast, our MTLs act on \emph{activation tensors} rather
than kernels, offering global projections and explicit control over the
accuracy--compactness trade-off.

\paragraph{Rank analysis}
Sedghi~\emph{et al.}~\cite{sedghi2019singular} characterized rapid spectral decay in
convolutional layers. The effective rank~\cite{roy2007effective} provides a continuous
measure of effective dimensionality. Idelbayev and
Carreira-Perpi\~{n}\'{a}n~\cite{idelbayev2020low} showed rank-aware compression
outperforms uniform-rank approaches; Schotth\"{o}fer~\emph{et
al.}~\cite{schotthoefer2022low} framed low-rank discovery as a differential equation
problem. Our \textbf{Rk-MTL} uses effective rank directly as a layer-selection
criterion.

\section{Proposed Method}
\label{sec:proposed_method}

\subsection{Multilinear Transformation Layer (MTL)}

\begin{figure}[!t]
\centering
\includegraphics[width=0.75\linewidth]{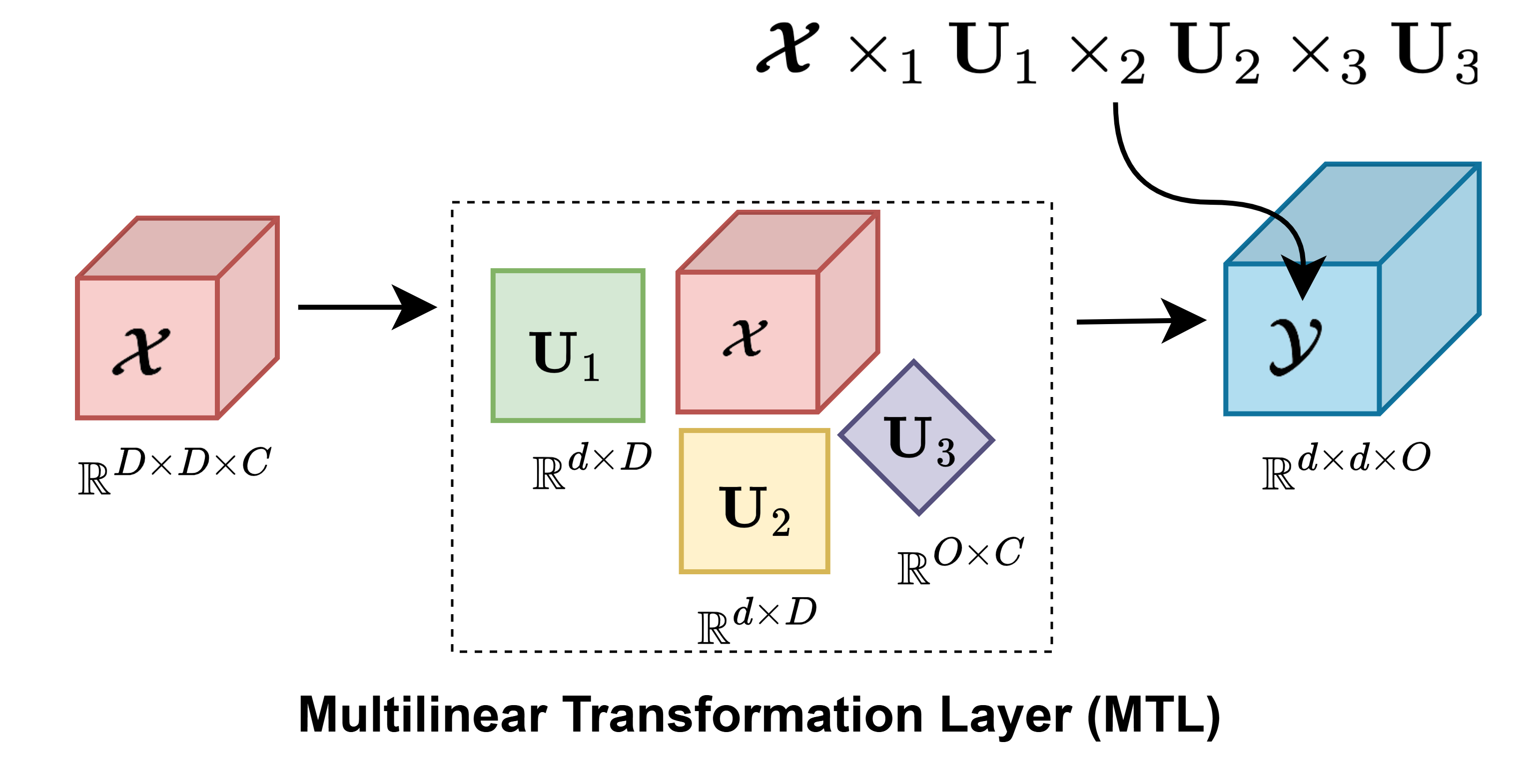}
\caption{Multilinear Transformation Layer (MTL). All trainable parameters reside in
$\mathbf U_1, \mathbf U_2, \mathbf U_3$, eliminating dependence on a spatial kernel $k$.}
\label{fig:MTL}
\end{figure}

Scalars, vectors, matrices, and tensors are denoted by non-bold, bold lowercase, bold
uppercase, and bold calligraphic letters, respectively (e.g., $x$; $\mathbf{x}$;
$\mathbf{U}_1$; $\tX, \tY$). In a standard convolutional layer $l+1$, the input
$\tX^{(l)} \in \mathbb{R}^{D \times D \times C}$ is convolved with filters
$\tF^{(l+1)} \in \mathbb{R}^{k \times k \times C \times O}$ to produce
$\tX^{(l+1)} \in \mathbb{R}^{d \times d \times O}$:
\begin{align}
    \mathcal{Y}(i,j,p) = \left\langle \tX_{i,j}, \tF(:,:,:,p) \right\rangle.
    \label{eq:cnn}
\end{align}
An MTL replaces this with trainable multilinear projections across all tensor modes:
\begin{equation}
    \tY = \tX \times_1 \mathbf{U}_1 \times_2 \mathbf{U}_2 \times_3 \mathbf{U}_3,
    \label{eq:mtl}
\end{equation}
where $\mathbf{U}_1, \mathbf{U}_2 \in \mathbb{R}^{d \times D}$ project spatial modes
and $\mathbf{U}_3 \in \mathbb{R}^{O \times C}$ mixes channels (Fig.~\ref{fig:MTL}).
The element-wise form is given in~\eqref{eq:yexp}. All factor matrices are learned via
standard backpropagation without specialized procedures.
\begin{equation}
     \mathcal{Y}(j_1, j_2, j_3)
     =
     \sum_{i_1=1}^{D}
     \sum_{i_2=1}^{D}
     \sum_{i_3=1}^{C}
     \left[
     \mathcal{X}(i_1,i_2,i_3)
     \prod_{n=1}^{2} U_n(j_n,i_n)
     \right]
     U_3(j_3,i_3),
     \quad \forall j_1,j_2,j_3.
     \label{eq:yexp}
\end{equation}

\paragraph{Novelty and distinction from prior work.}
Unlike Kossaifi~\emph{et al.}~\cite{kossaifi2017tensor}, whose Tensor Contraction
Layers (TCLs) replace \emph{fully connected} layers acting on flattened feature
vectors, our MTL replaces \emph{convolutional} layers directly, acting on
three-dimensional activation tensors $\tX \in \mathbb{R}^{D \times D \times C}$
via mode-wise projections. This is non-trivial: replacing convolutions requires
preserving spatial structure for both classification and detection. To the best of
our knowledge, this is the first work to systematically replace convolutional layers
with activation-level multilinear transformations, complemented by data-driven rank
analysis for layer selection.

\subsection{D-MTL: Depth-Selective Replacement}
\label{subsec:dmtl}

\textbf{D-MTL} replaces the final $T$ convolutional layers with MTLs. The
hyperparameter $T$ is a single, interpretable knob: small $T$ preserves expressive
power while larger $T$ increases compaction. This is motivated by the well-established
observation that deeper CNN layers encode increasingly abstract representations with
higher representational redundancy~\cite{zeiler2014visualizing}, where spatial locality
becomes less critical and global correlations dominate.

\subsection{Rk-MTL: Rank-Selective Replacement}
\label{subsec:rkmtl}

Depth alone is an imperfect proxy for compressibility---some layers encode information
in a low-dimensional subspace regardless of their
position~\cite{sedghi2019singular}. \textbf{Rk-MTL} uses the \emph{effective rank} of
each layer's weight tensor as a principled, data-driven criterion.

For layer $\ell$ with weight tensor $\tF^{(\ell)} \in \mathbb{R}^{k \times k \times C
\times O}$, reshape to $\mathbf{W}^{(\ell)} \in \mathbb{R}^{O \times k^2 C}$ with
singular values $\sigma_1, \ldots, \sigma_m$ and normalized weights
$p_i = \sigma_i / \sum_{j} \sigma_j$. The effective rank~\cite{roy2007effective} is:
\begin{equation}
\reff\!\left(\mathbf{W}^{(\ell)}\right) =
    \exp\!\left(-\sum_{i=1}^{m} p_i \log p_i\right),
    \label{eq:eff_rank}
\end{equation}
then the normalized effective rank is defined as:
\begin{equation}
    \reffbar\!\left(\mathbf{W}^{(\ell)}\right)=
    \frac{\reff\!\left(\mathbf{W}^{(\ell)}\right)}{m}
    \in (0,1].
    \label{eq:norm_eff_rank}
\end{equation}
Values of $\reffbar \ll 1$ indicate that information content is concentrated in a
low-dimensional subspace---precisely where MTL replacement is most effective. Given
threshold $\tau$, Rk-MTL: (1)~trains the baseline CNN to convergence; (2)~computes
$\reffbar(\mathbf{W}^{(\ell)})$ via a single SVD pass per layer;
(3)~forms $\mathcal{S}_\tau = \{\ell : \reffbar(\mathbf{W}^{(\ell)}) < \tau\}$; and
(4)~retrains the resulting hybrid from scratch. Lower $\tau$ replaces only the most
compressible layers; higher $\tau$ admits more replacements. Rk-MTL relaxes D-MTL's
depth assumption and directly targets layers with low intrinsic dimensionality,
complementing D-MTL for architectures with irregular rank profiles.

\subsection{Model Size and Computational Complexity}

\begin{table}[!htbp]
\centering
\caption{Parameters and computational cost: standard convolution vs.\ the proposed MTL.}
\label{tab:parameter_computational_complexity_comparison}
\begin{tabular}{@{}lcc@{}}
\toprule
{Method} & {\# Params} & {MACs} \\
\midrule
Conv & $k^2 C O$ & $\mathcal{O}(k^2 D^2 C O)$ \\[4pt]
MTL  & $2 d D + C O$ &
$\mathcal{O}\!\left(\min\left\{\begin{array}{l}
D^2 C d + D C d^2 + C d^2 O,\\
D^2 C d + D C d O + D d^2 O,\\
D^2 C O + D^2 d O + D d^2 O
\end{array}\right\}\right)$ \\
\bottomrule
\end{tabular}
\end{table}

Table~\ref{tab:parameter_computational_complexity_comparison} compares Conv and MTL.
MTL eliminates kernel dependence: parameter count reduces to $2dD + CO$, scaling
linearly with spatial dimensions rather than quadratically in $k$. Contractions
in~\eqref{eq:mtl} are evaluated in order $\times_3, \times_1, \times_2$ (channel
mixing first), which minimizes MACs when $C, O \gg D$---a condition satisfied in every
deep layer targeted by D-MTL and Rk-MTL across all three architectures. Whether
MAC reductions translate to lower wall-clock latency depends on input resolution and
hardware kernel availability, as discussed in Section~\ref{subsec:flops}.

\section{Experimental Studies}
\label{sec:experiment}

We evaluate MTLs on three benchmarks: ResNet-50 on ImageNet-1K (Exp.~1), ResNet-101
on CIFAR-10 (Exp.~2), and YOLOv11x on DOTA-v1.0 (Exp.~3). All contractions are
performed in the order $\times_3, \times_1, \times_2$.

\subsection{Experiment 1: ImageNet-1K Classification}
\label{subsec:exp_imagenet}

\subsubsection{Settings}
ResNet-50~\cite{he2016deep} on ImageNet-1K~\cite{krizhevsky2017imagenet} (1.28M
training / 50K validation, 1{,}000 classes). SGD with momentum 0.9, initial LR 0.1
with cosine decay, weight decay $10^{-4}$, batch size 256, 90 epochs. D-MTL replaces
$T \in \{5, 15, 45\}$ layers; Rk-MTL uses $\tau \in \{0.88, 0.91, 0.92\}$ computed
from baseline weights. Comparisons: LR~\cite{tai2016convolutional} ($K \in \{209, 250,
298\}$) and MLconv~\cite{tran2018improving} ($R \in \{1, 3, 6\}$).

\subsubsection{Results and Discussion}

\begin{table}[!htbp]
  \centering
  \caption{Exp.\ 1: Top-1/Top-5 accuracy (\%) and model size (M) for ResNet-50 on
  ImageNet-1K. $N$ = number of layers replaced.}
  \label{tab:resnet50_imagenet_result}
  \begin{tabular}{lcccc}
    \toprule
    {Config} & {Top-1} & {Top-5} & {\# Params} & {$N$} \\
    \midrule
    \multicolumn{5}{c}{\textit{ResNet-50 (baseline)}} \\
    --         & 76.70 & 93.22 & 25.56 & -- \\
    \hline
    \multicolumn{5}{c}{\textit{LR~\cite{tai2016convolutional}}} \\
    $K=209$    & 71.58 & 90.38 & 15.51 & -- \\
    $K=250$    & 68.87 & 88.83 & 18.25 & -- \\
    $K=298$    & 71.38 & 90.40 & 21.35 & -- \\
    \hline
    \multicolumn{5}{c}{\textit{MLconv~\cite{tran2018improving}}} \\
    $R=1$      & 75.49 & 92.55 & 15.51 & -- \\
    $R=3$      & 74.69 & 92.09 & 18.07 & -- \\
    $R=6$      & 75.70 & 92.56 & 21.92 & -- \\
    \hline
    \multicolumn{5}{c}{\textit{D-MTL (Ours)}} \\
    $T=45$     & 70.34          & 89.05          & 15.62 & 45 \\
    $T=15$     & \textbf{75.17} & \textbf{92.33} & 18.22 & 15 \\
    $T=5$      & \textbf{75.82} & \textbf{92.83} & 21.36 & 5  \\
    \hline
    \multicolumn{5}{c}{\textit{Rk-MTL (Ours)}} \\
    $\tau=0.92$  & 63.95 & 84.96 & 15.53 & 17 \\
    $\tau=0.91$  & 69.95 & 89.22 & 17.75 & 14 \\
    $\tau=0.88$  & \textbf{75.68} & \textbf{92.67} & 21.68 & 8 \\
    \bottomrule
  \end{tabular}
\end{table}

\begin{figure}[!htbp]
    \centering
    \includegraphics[width=0.75\linewidth]{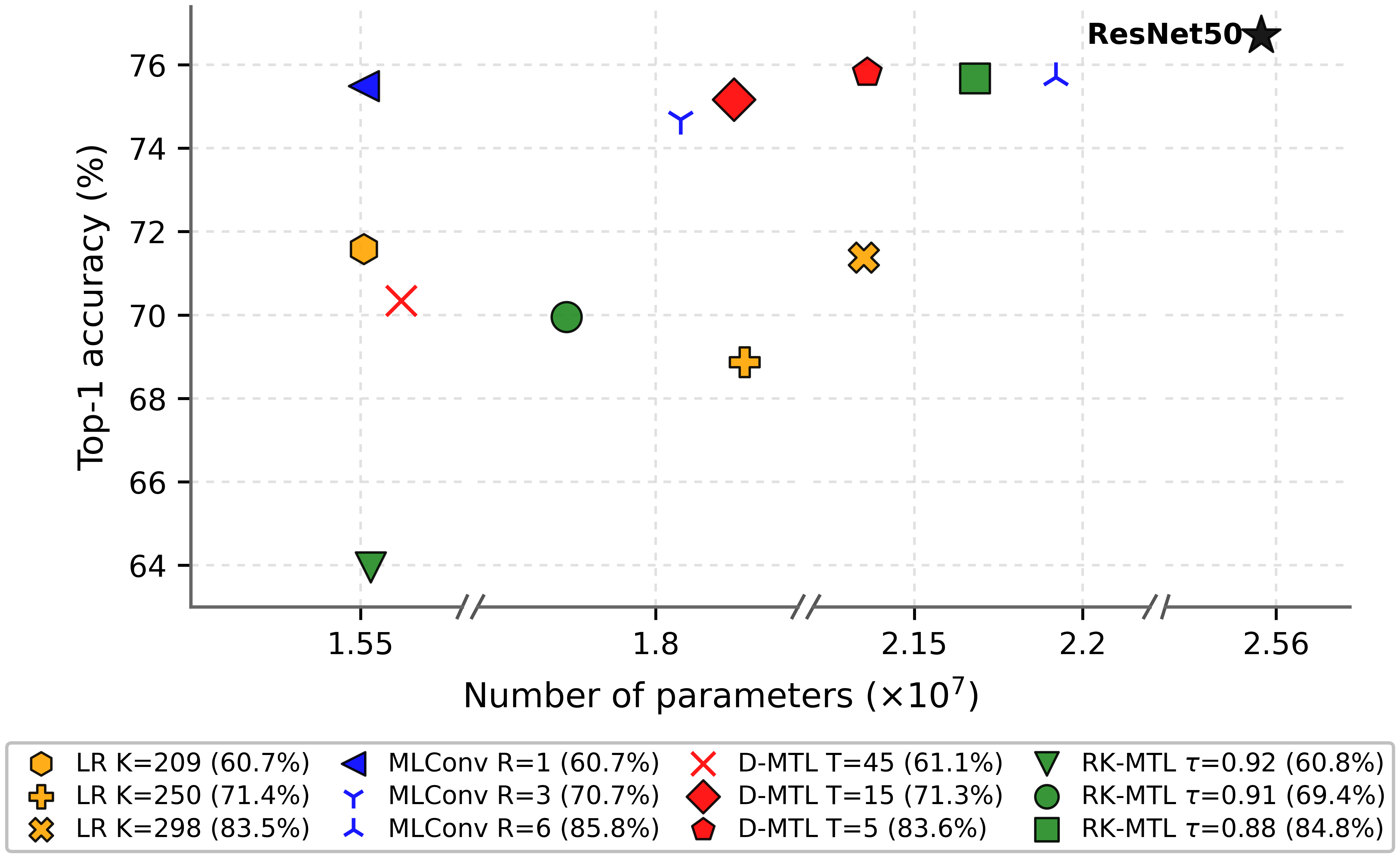}
    \caption{Exp.\ 1: Accuracy--parameter trade-off for ResNet-50 on ImageNet-1K.
    The Pareto frontier of D-MTL dominates LR across all parameter budgets; Rk-MTL
    ($\tau{=}0.88$) achieves competitive accuracy at a comparable parameter count.}
    \label{fig:imagenet1k_result}
\end{figure}

\begin{figure}[!htbp]
    \centering
    \includegraphics[width=0.55\linewidth]{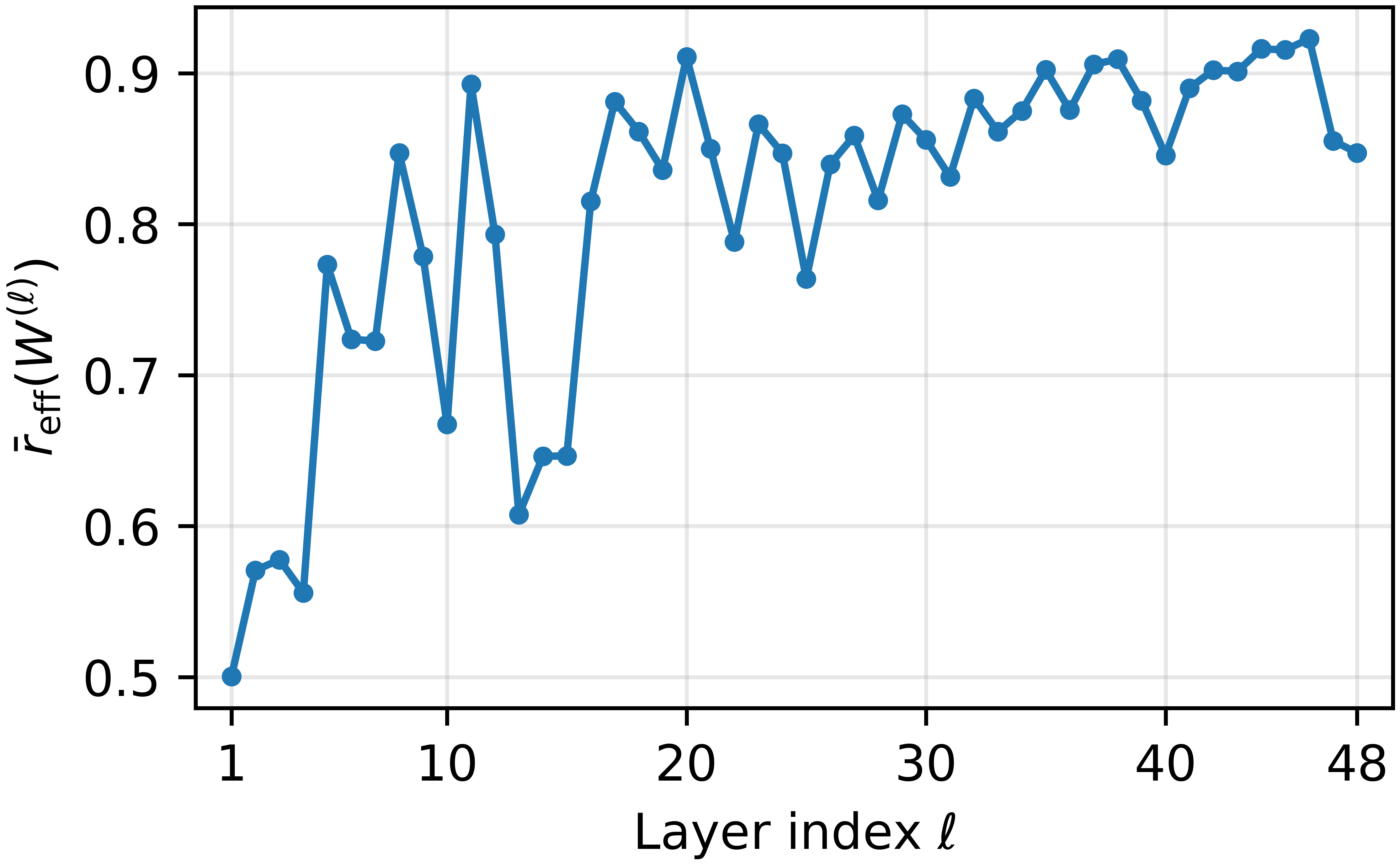}
    \caption{Exp.\ 1: Per-layer $\reffbar(\mathbf{W}^{(\ell)})$ for ResNet-50 on
    ImageNet-1K. Unlike ResNet-101, no contiguous low-rank collapse occurs; most layers
    maintain $\reffbar > 0.5$, explaining why the practical operating point is
    $\tau{=}0.88$.}
    \label{fig:imagenet1k_eff_rank}
\end{figure}

\paragraph{D-MTL}
Table~\ref{tab:resnet50_imagenet_result} shows D-MTL consistently outperforms LR. At
${\sim}21$M parameters, D-MTL ($T{=}5$) achieves 75.82\% Top-1 vs.\ LR ($K{=}298$) at
71.38\%---a 4.4~pp improvement. At ${\sim}18$M, D-MTL ($T{=}15$) at 75.17\%
outperforms LR ($K{=}250$) at 68.87\% by 6.3~pp. The accuracy gap is at most 1.5~pp
at $T{=}15$, and the D-MTL Pareto frontier dominates LR across all budgets
(Fig.~\ref{fig:imagenet1k_result}).

\paragraph{Rk-MTL}
Fig.~\ref{fig:imagenet1k_eff_rank} shows ResNet-50 does not exhibit a contiguous
low-rank collapse; most layers maintain $\reffbar > 0.5$. At $\tau{=}0.88$ (8 layers),
Rk-MTL achieves 75.68\% Top-1 with 21.68M parameters---within 0.14~pp of D-MTL
($T{=}5$)---and reduces inference latency by 41.7\% (Table~\ref{tab:flops}), as these
rank-selected layers overlap with computationally dominant layers at $224{\times}224$.
Aggressive thresholds ($\tau{\ge}0.91$) replace layers lacking genuine low-rank
structure, causing significant accuracy loss. All variants converge smoothly without
special optimization procedures.

\subsection{Experiment 2: CIFAR-10 Classification}
\label{subsec:exp_cifar}

\subsubsection{Settings}
ResNet-101~\cite{he2016deep} on CIFAR-10~\cite{krizhevsky2009learning}, 200 epochs,
batch 128, LR $10^{-3}$, weight decay $10^{-5}$. D-MTL: $T \in \{3, 15, 42\}$.
Rk-MTL: $\tau \in \{0.01, 0.3, 0.9\}$, ranks computed post-convergence; hybrid
retrained from scratch. Comparisons: LR ($K \in \{229, 260, 300\}$) and MLconv ($R \in
\{4, 6, 8\}$). Data-limited regime: $2/5$ training subset.

\subsubsection{Results and Discussion}
\begin{figure}[t!]
\centering
\includegraphics[width=\linewidth]{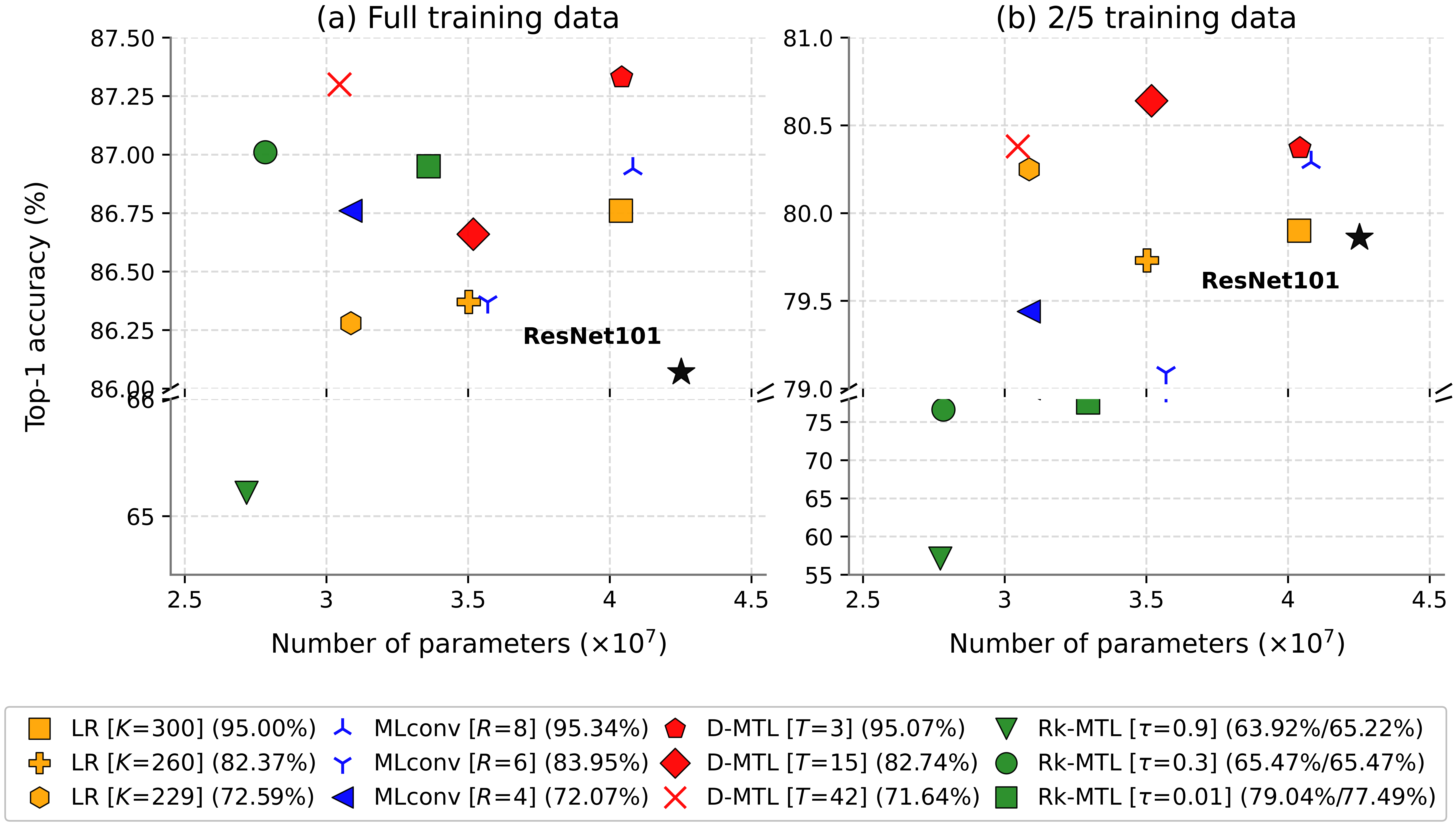}
\caption{Exp.\ 2: Accuracy vs.\ parameters for ResNet-101 on CIFAR-10 (full and $2/5$
reduced data). \textbf{D-MTL} and \textbf{Rk-MTL} in well-calibrated configurations
lie on a more favorable frontier than the baseline and prior methods (LR, MLconv).
Best viewed in color.}
\label{fig:cifar10_result}
\end{figure}

Fig.~\ref{fig:cifar10_result} plots the accuracy--parameter trade-off.

\begin{table}[!htbp]
  \centering
  \caption{Exp.\ 2: Validation accuracy (\%) and model size (M) for ResNet-101 on
  CIFAR-10. For Rk-MTL, $N$ is reported as Full\,/\,$2/5$.}
  \label{tab:ResNet-101_cifar10_result}
  \begin{tabular}{lccc}
    \toprule
    {Config} & {Val Acc (Full / 2/5)} & {\# Params} & {$N$} \\
    \midrule
    \multicolumn{4}{c}{\textit{ResNet-101 (baseline)}} \\
    --         & 86.07 / 79.86 & 42.52 & -- \\
    \hline
    \multicolumn{4}{c}{\textit{LR~\cite{tai2016convolutional}}} \\
    $K=229$      & 86.28 / 80.52 & 30.86 & -- \\
    $K=260$      & 87.22 / 79.73 & 35.03 & -- \\
    $K=300$      & 86.76 / 79.90 & 40.39 & -- \\
    \hline
    \multicolumn{4}{c}{\textit{MLconv~\cite{tran2018improving}}} \\
    $R=4$        & 86.76 / 79.44 & 30.85 & -- \\
    $R=6$        & 86.31 / 79.09 & 35.22 & -- \\
    $R=8$        & 86.94 / 80.29 & 40.82 & -- \\
    \hline
    \multicolumn{4}{c}{\textit{D-MTL (Ours)}} \\
    $T=42$       & \textbf{87.30} / 80.38 & 30.46 & 42 \\
    $T=15$       & 86.66 / \textbf{80.64} & 35.18 & 15 \\
    $T=3$        & \textbf{87.33} / 80.37 & 40.42 & 3  \\
    \hline
    \multicolumn{4}{c}{\textit{Rk-MTL (Ours)}} \\
    $\tau=0.9$  & 65.20 / 57.11 & 27.18 / 27.73 & 22 / 32 \\
    $\tau=0.3$  & \textbf{87.01} / 76.63 & 27.84 / 27.84 & 19 / 28 \\
    $\tau=0.01$ & 86.95 / 77.55 & 33.61 / 32.95 & 11 / 19 \\
    \bottomrule
  \end{tabular}
\end{table}

\paragraph{D-MTL}
D-MTL consistently reduces parameters while preserving or improving accuracy. With
$T{=}42$, it reaches 87.30\%---above the 86.07\% baseline---with only 30.46M
parameters (${\sim}28\%$ fewer). $T{=}3$ achieves 87.33\% at ${\sim}5\%$ compaction.
On the $2/5$ subset, the baseline drops 7.22~pp; D-MTL ($T{=}15$) declines by only
6.02~pp, demonstrating stronger data efficiency.

\begin{figure}[!t]
    \centering
    \begin{subfigure}[b]{0.49\linewidth}
        \centering
        \includegraphics[width=\linewidth]{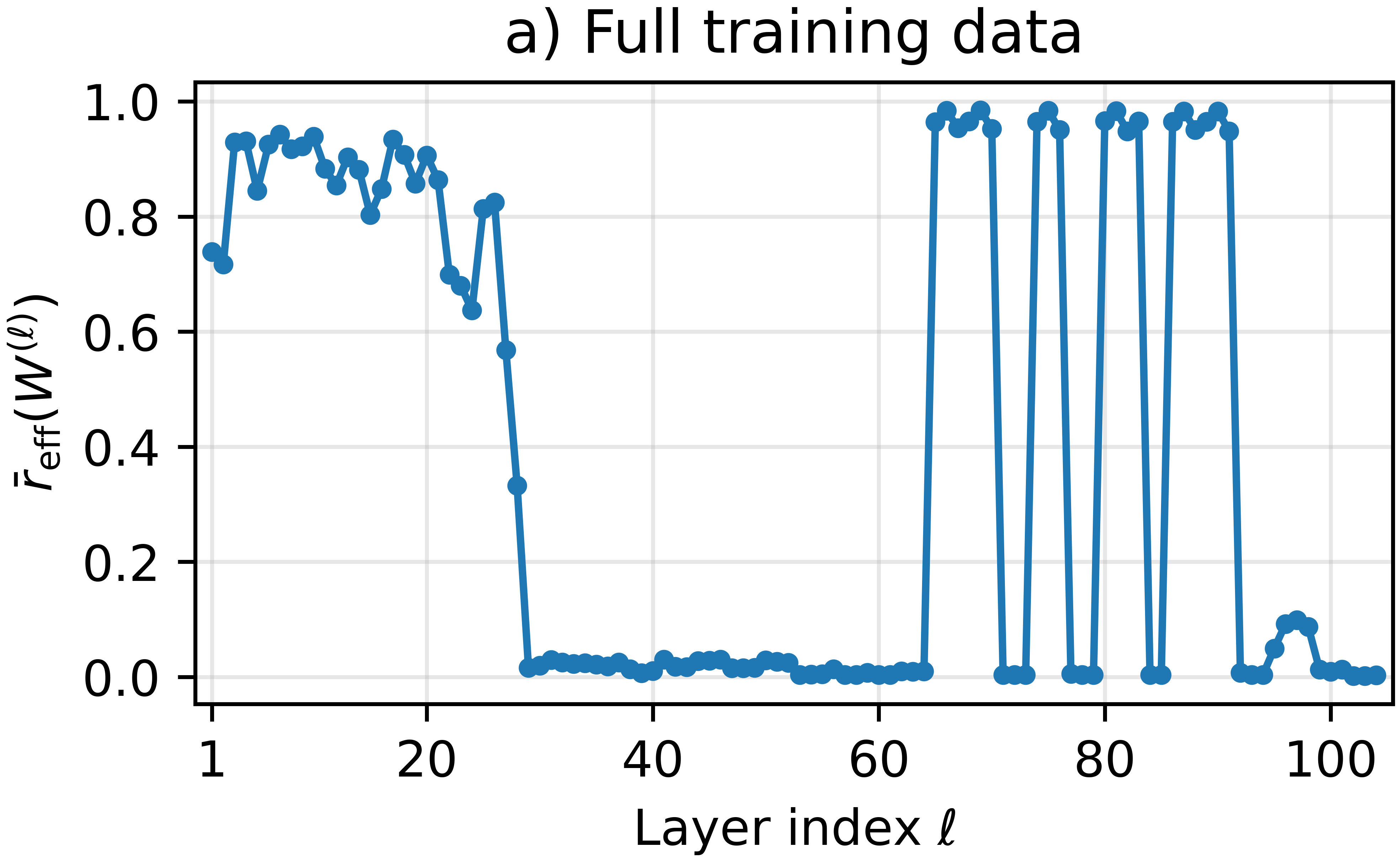}
        \caption{Full data}
    \end{subfigure}
    \hfill
    \begin{subfigure}[b]{0.49\linewidth}
        \centering
        \includegraphics[width=\linewidth]{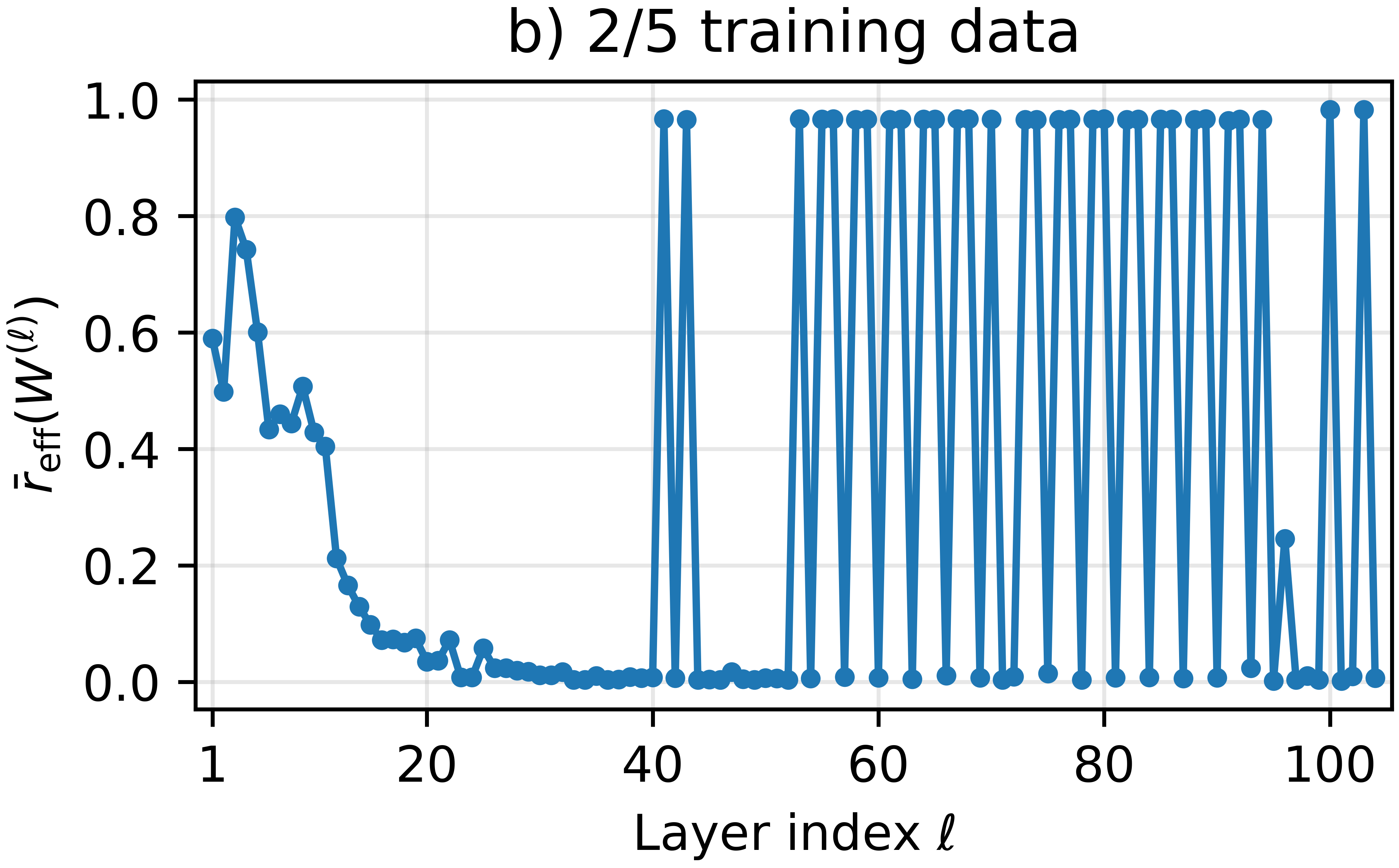}
        \caption{$2/5$ data}
    \end{subfigure}
    \caption{Exp.\ 2: Per-layer $\reffbar(\mathbf{W}^{(\ell)})$ for ResNet-101 baseline.
    (a) Layers $\ell\!\in\![28,65]$ collapse to near-zero rank. (b) Low-rank region
    expands under reduced data, explaining larger $N$ and stronger Rk-MTL gains.}
    \label{fig:cifar10_eff_rank}
\end{figure}

\paragraph{Rk-MTL}
Fig.~\ref{fig:cifar10_eff_rank} shows that under full data, layers $\ell \in [28, 65]$
collapse to near-zero effective rank. Under $2/5$ data, the low-rank region expands to
earlier layers, directly explaining the larger $N$ (e.g., 22 vs.\ 32 at $\tau{=}0.9$).
At moderate thresholds ($\tau{=}0.3$, $\tau{=}0.01$), Rk-MTL yields 87.01\% and
86.95\% with 27.84M and 33.61M parameters---competitive with D-MTL. The aggressive
$\tau{=}0.9$ replaces layers without genuinely low rank, causing accuracy collapse to
65.20\%, underscoring the importance of calibrating $\tau$ below the architecture's
actual rank concentration level.

\subsection{Experiment 3: DOTA-v1.0 Object Detection}
\label{subsec:exp_dota}

\subsubsection{Settings}
YOLOv11x~\cite{yolo11_ultralytics,jegham2025yoloevolution} on
DOTA-v1.0~\cite{ding2021dotav1}, 300 epochs, batch 16, Adam. D-MTL replaces $T \in
\{17, 24, 60, 61\}$ convolutional layers (excluding detection head). Rk-MTL uses $\tau
\in \{0.81, 0.83, 0.87, 0.90\}$. Comparisons: LR ($K \in \{180, 220, 265, 300\}$),
MLconv ($R \in \{1, 2, 4, 5\}$). Both full and $2/3$ data splits are evaluated.

\subsubsection{Results and Discussion}
\begin{figure}[!htbp]
\centering
\includegraphics[width=\linewidth]{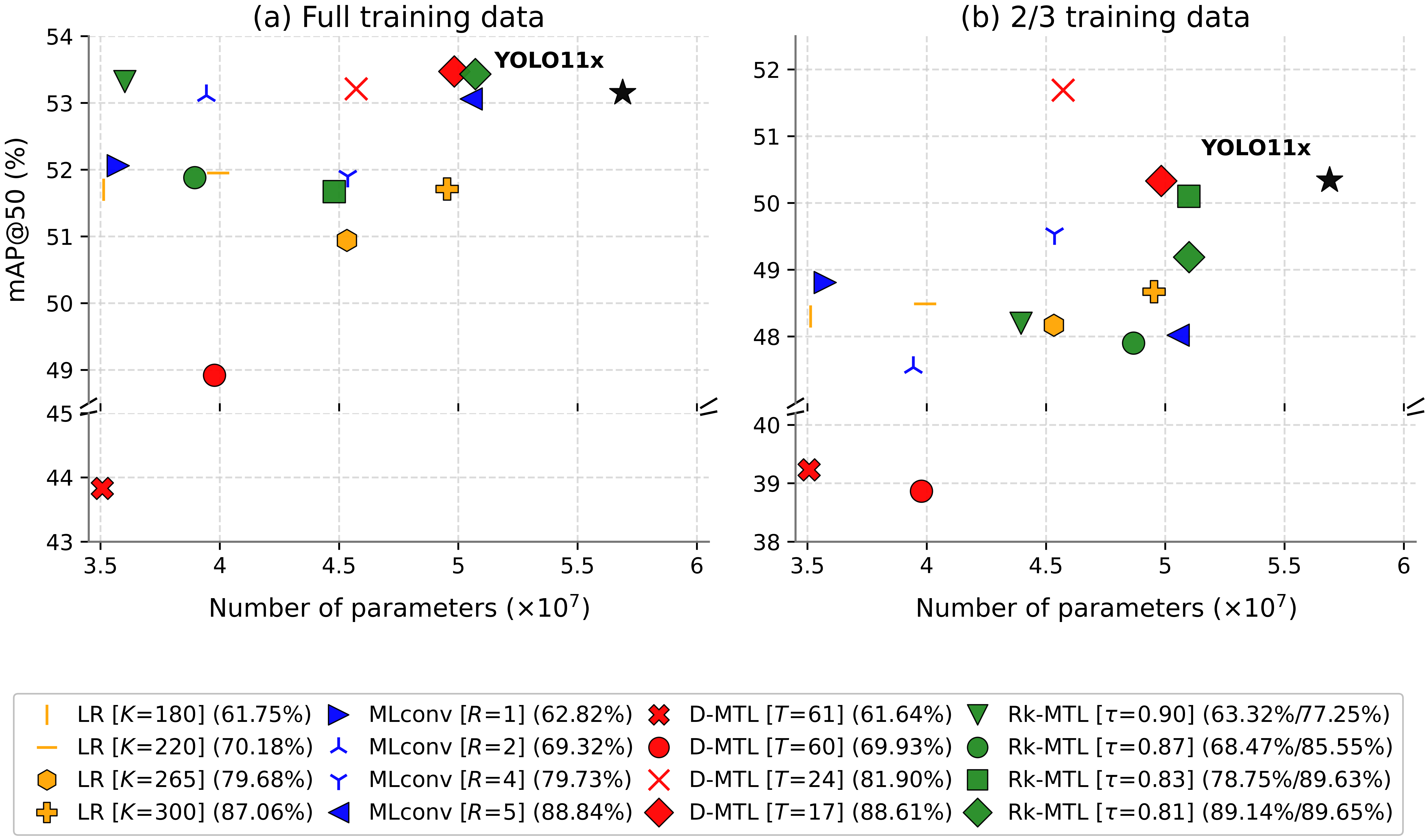}
\caption{Exp.\ 3: mAP@50 vs.\ parameters for YOLOv11x on DOTA-v1 (full and $2/3$
reduced data). D-MTL and Rk-MTL in well-calibrated configurations outperform all LR and
MLconv baselines. Best viewed in color.}
\label{fig:dotav1_result}
\end{figure}

Fig.~\ref{fig:dotav1_result} plots the mAP@50--parameter trade-off.

\paragraph{D-MTL}
D-MTL matches or exceeds YOLOv11x accuracy while reducing parameters by 12--20\%. With
$T{=}17$, it achieves 53.47\% mAP@50 (vs.\ baseline 53.15\%) with 49.83M parameters;
with $T{=}24$, 53.21\% mAP@50 with 45.72M parameters. All LR and MLconv configurations
fall below baseline accuracy at comparable budgets. On $2/3$ data, D-MTL ($T{=}24$)
maintains 51.69\% mAP@50 vs.\ baseline 50.34\%, confirming improved data efficiency.

\begin{figure}[!htbp]
    \centering
    \begin{subfigure}[b]{0.49\linewidth}
        \centering
        \includegraphics[width=\linewidth]{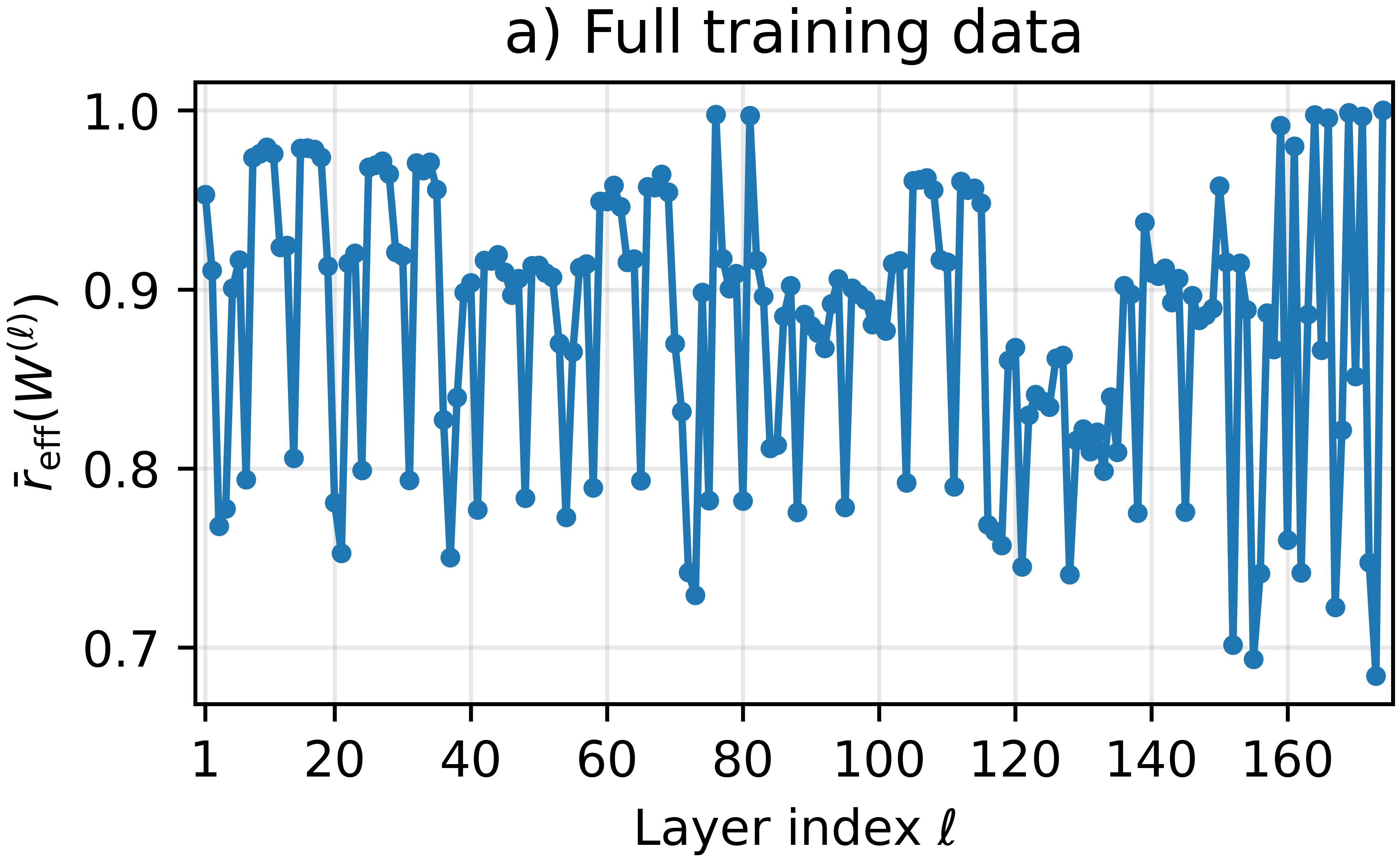}
        \caption{Full data}
    \end{subfigure}
    \hfill
    \begin{subfigure}[b]{0.49\linewidth}
        \centering
        \includegraphics[width=\linewidth]{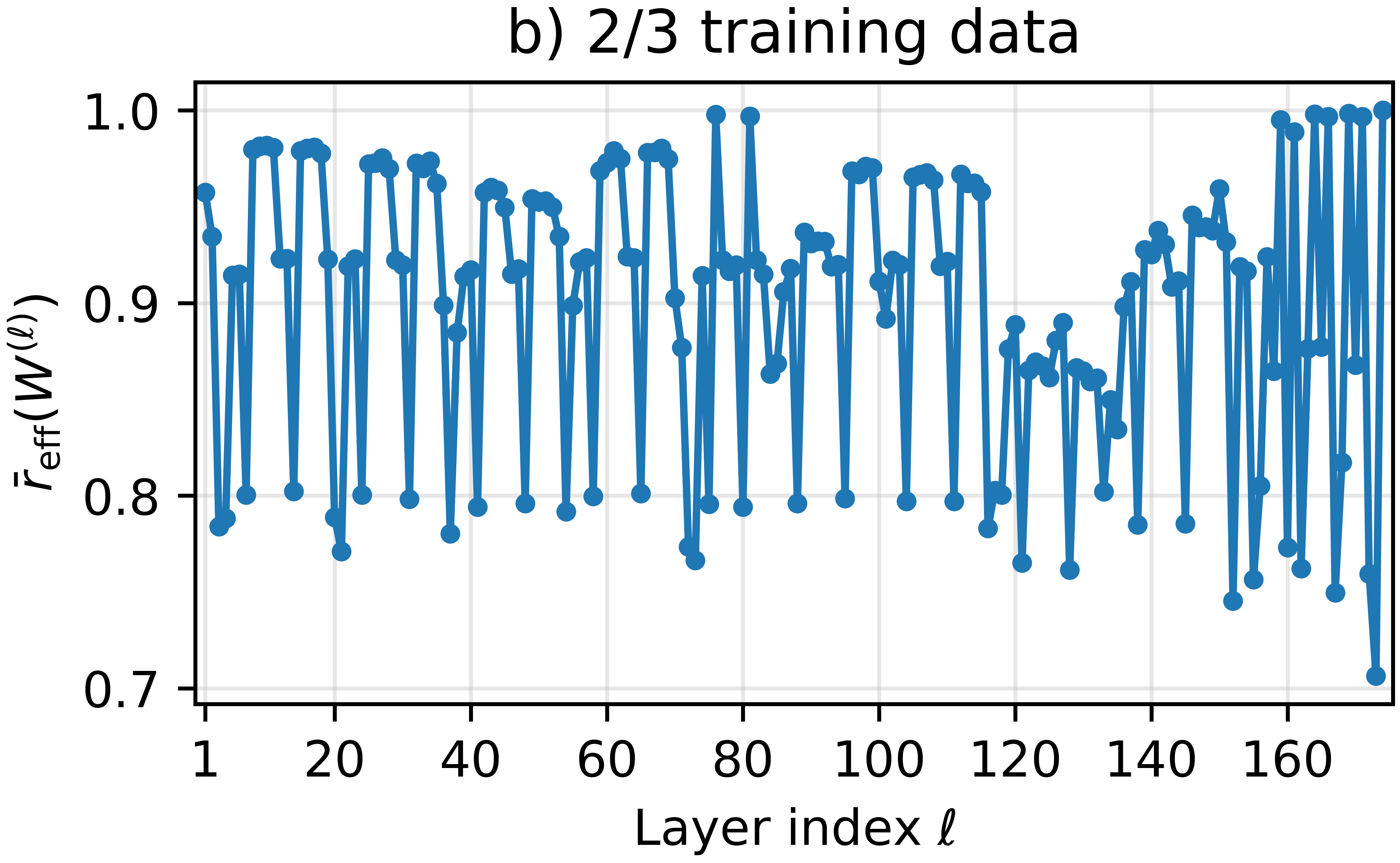}
        \caption{$2/3$ data}
    \end{subfigure}
    \caption{Exp.\ 3: Per-layer $\reffbar(\mathbf{W}^{(\ell)})$ for YOLOv11x baseline.
    All layers sustain high rank ($\reffbar \gtrsim 0.7$) with oscillatory profile. Under
    reduced data, \emph{fewer} layers fall below $\tau$ (opposite of ResNet-101).}
    \label{fig:dotav1_eff_rank}
\end{figure}

\paragraph{Rk-MTL}
Fig.~\ref{fig:dotav1_eff_rank} shows all YOLOv11x layers maintain $\reffbar \gtrsim
0.7$ with an oscillatory profile---in sharp contrast to ResNet-101---so $\tau$ must be
set near the global rank level ($\tau \in [0.81, 0.90]$). At $\tau{=}0.81$ (3 layers),
Rk-MTL matches D-MTL ($T{=}17$) at 53.43\% mAP@50. Aggressive $\tau{=}0.90$ achieves
53.32\% with only 36.02M parameters. Under $2/3$ data, $\tau{=}0.81$ yields 49.19\%
mAP@50, marginally below baseline, so D-MTL ($T{=}24$) is the stronger data-limited
choice.

\begin{table}[!htbp]
  \centering
  \caption{Exp.\ 3: mAP@50 (\%) and model size (M) for YOLOv11x on DOTA-v1.
  For Rk-MTL, $N$ is reported as Full\,/\,$2/3$.}
  \label{tab:yolov11x_map50_dotav1}
  \begin{tabular}{lccc}
    \toprule
    {Config} & {mAP@50 (Full / 2/3)} & {\# Params} & {$N$} \\
    \midrule
    \multicolumn{4}{c}{\textit{YOLOv11x (baseline)}} \\
    --         & 53.15 / 50.34 & 56.89 & -- \\
    \hline
    \multicolumn{4}{c}{\textit{LR~\cite{tai2016convolutional}}} \\
    $K=180$      & 51.70 / 48.30 & 35.13 & -- \\
    $K=220$      & 51.95 / 48.49 & 39.93 & -- \\
    $K=265$      & 50.94 / 48.17 & 45.33 & -- \\
    $K=300$      & 51.71 / 48.67 & 49.53 & -- \\
    \hline
    \multicolumn{4}{c}{\textit{MLconv~\cite{tran2018improving}}} \\
    $R=1$        & 52.06 / 48.81 & 35.74 & -- \\
    $R=2$        & 53.11 / 47.54 & 39.44 & -- \\
    $R=4$        & 51.90 / 49.54 & 45.36 & -- \\
    $R=5$        & 53.06 / 48.02 & 50.54 & -- \\
    \hline
    \multicolumn{4}{c}{\textit{D-MTL (Ours)}} \\
    $T=61$       & 43.83 / 39.23 & 35.07 & 61 \\
    $T=60$       & 48.92 / 38.86 & 39.78 & 60 \\
    $T=24$       & \textbf{53.21} / \textbf{51.69} & 45.72 & 24 \\
    $T=17$       & \textbf{53.47} / 50.33 & 49.83 & 17 \\
    \hline
    \multicolumn{4}{c}{\textit{Rk-MTL (Ours)}} \\
    $\tau=0.90$ & \textbf{53.32} / 48.20 & 36.02 / 43.95 & 23 / 11 \\
    $\tau=0.87$ & 51.88 / 47.90         & 38.95 / 48.67 & 13 / 10 \\
    $\tau=0.83$ & 51.67 / 50.10         & 44.80 / 50.99 & 8 / 2   \\
    $\tau=0.81$ & \textbf{53.43} / 49.19 & 50.71 / 51.00 & 3 / 2   \\
    \bottomrule
  \end{tabular}
\end{table}

\subsection{GMACs and Latency Analysis}
\label{subsec:flops}

\begin{table}[!t]
\centering
\caption{Whole-model computational efficiency. GMACs via \texttt{thop} on
$3{\times}224{\times}224$ (Exp.~1), $3{\times}32{\times}32$ (Exp.~2),
$3{\times}640{\times}640$ (Exp.~3). Latency: mean single-image inference time (ms)
over 1{,}000 GPU runs. $\Delta$ relative to respective baseline.}
\label{tab:flops}
\small
\begin{tabular}{@{}lrrrrrr@{}}
\toprule
Config & Params (M) & $\Delta$Params & GMACs & $\Delta$MACs & Latency (ms) & $\Delta$Latency \\
\midrule
\multicolumn{7}{l}{\textit{Exp.~1 --- ResNet-50 / ImageNet-1K ($224{\times}224$)}} \\
Baseline             & 25.56 & ---            & 4.130  & ---            & 0.617  & ---            \\
D-MTL ($T=45$)       & 15.62 & $\downarrow$38.9\% & 0.610  & $\downarrow$85.2\% & 1.432  & $\uparrow$132.1\% \\
D-MTL ($T=15$)       & 18.22 & $\downarrow$28.7\% & 2.940  & $\downarrow$28.8\% & 0.736  & $\uparrow$19.3\%  \\
D-MTL ($T=5$)        & 21.36 & $\downarrow$16.4\% & 3.750  & $\downarrow$9.2\%  & 0.638  & $\uparrow$3.4\%   \\
Rk-MTL ($\tau=0.92$) & 15.53 & $\downarrow$39.3\% & 2.280  & $\downarrow$44.8\% & 0.698  & $\uparrow$13.1\%  \\
Rk-MTL ($\tau=0.91$) & 17.75 & $\downarrow$30.6\% & 2.520  & $\downarrow$39.0\% & 0.395  & $\downarrow$36.0\% \\
Rk-MTL ($\tau=0.88$) & 21.68 & $\downarrow$15.2\% & 3.210  & $\downarrow$22.3\% & 0.360  & $\downarrow$41.7\% \\
\midrule
\multicolumn{7}{l}{\textit{Exp.~2 --- ResNet-101 / CIFAR-10 ($32{\times}32$)}} \\
Baseline             & 42.52 & ---            & 0.159  & ---            & 5.930  & ---            \\
D-MTL ($T=42$)       & 30.46 & $\downarrow$28.4\% & 0.137  & $\downarrow$13.8\% & 9.280  & $\uparrow$56.5\%  \\
D-MTL ($T=15$)       & 35.18 & $\downarrow$17.3\% & 0.156  & $\downarrow$2.1\%  & 7.075  & $\uparrow$19.3\%  \\
D-MTL ($T=3$)        & 40.42 & $\downarrow$4.9\%  & 0.157  & $\downarrow$1.3\%  & 6.130  & $\uparrow$3.4\%   \\
Rk-MTL ($\tau=0.9$)  & 27.18 & $\downarrow$36.1\% & 0.136  & $\downarrow$14.5\% & 7.018  & $\uparrow$18.3\%  \\
Rk-MTL ($\tau=0.3$)  & 27.84 & $\downarrow$34.5\% & 0.120  & $\downarrow$24.5\% & 7.529  & $\uparrow$27.0\%  \\
Rk-MTL ($\tau=0.01$) & 33.61 & $\downarrow$20.9\% & 0.116  & $\downarrow$27.0\% & 7.947  & $\uparrow$34.0\%  \\
\midrule
\multicolumn{7}{l}{\textit{Exp.~3 --- YOLOv11x / DOTA-v1 ($640{\times}640$)}} \\
Baseline             & 56.89 & ---            & 97.242 & ---            & 16.201 & ---            \\
D-MTL ($T=61$)       & 35.07 & $\downarrow$38.3\% & 80.173 & $\downarrow$17.6\% & 21.248 & $\uparrow$31.1\%  \\
D-MTL ($T=60$)       & 39.78 & $\downarrow$30.1\% & 81.316 & $\downarrow$16.4\% & 21.113 & $\uparrow$30.3\%  \\
D-MTL ($T=24$)       & 45.72 & $\downarrow$19.6\% & 89.823 & $\downarrow$7.6\%  & 16.113 & $\downarrow$0.5\%  \\
D-MTL ($T=17$)       & 49.83 & $\downarrow$12.4\% & 95.229 & $\downarrow$2.1\%  & 14.400 & $\downarrow$11.1\% \\
Rk-MTL ($\tau=0.90$) & 36.02 & $\downarrow$36.7\% & 82.332 & $\downarrow$15.3\% & 16.440 & $\uparrow$1.5\%   \\
Rk-MTL ($\tau=0.87$) & 38.95 & $\downarrow$31.5\% & 85.475 & $\downarrow$12.1\% & 14.203 & $\downarrow$12.3\% \\
Rk-MTL ($\tau=0.83$) & 44.80 & $\downarrow$21.2\% & 88.407 & $\downarrow$9.1\%  & 12.307 & $\downarrow$24.0\% \\
Rk-MTL ($\tau=0.81$) & 50.71 & $\downarrow$10.9\% & 94.620 & $\downarrow$2.7\%  & \textbf{11.638} & $\downarrow$\textbf{28.2\%} \\
\bottomrule
\end{tabular}
\end{table}

Several patterns emerge from Table~\ref{tab:flops}.

\paragraph{MAC reductions scale with input resolution}
On Exp.~1, D-MTL ($T{=}15$) achieves a 28.8\% MAC reduction alongside a 28.7\%
parameter reduction. On Exp.~2, replacing 42 layers yields only 13.8\% fewer
whole-model MACs despite a 28.4\% parameter reduction, because early high-resolution
layers dominate computation and are not replaced. On Exp.~3, $T{=}60$ achieves a
16.4\% MAC reduction with 30.1\% parameter reduction at $640{\times}640$ input.

\paragraph{Latency does not always track MACs}
\texttt{torch.nn.Conv2d} benefits from vendor-optimized cuDNN kernels (Winograd,
FFT-based, or direct GEMM), whereas MTL mode products execute as general BLAS calls
without the same hardware specialization. This kernel-dispatch overhead dominates at
small input resolutions, causing latency increases for D-MTL on Exps.~1 and 2. For
Rk-MTL on ImageNet-1K ($224{\times}224$), rank-guided selection targets computationally
dominant layers, yielding up to 41.7\% latency reduction. At large input (Exp.~3),
D-MTL ($T{=}17$: $-11.1\%$) and Rk-MTL ($\tau{=}0.81$: $-28.2\%$) confirm that
latency gains are achievable when replaced layers are both computationally significant
and spatially large. Hardware-aware kernel fusion for MTL mode products is a natural
direction for future work.

\section{Conclusion}
\label{sec:conclusion}

We presented two complementary MTL variants as efficient, drop-in replacements for
convolutional layers. \textbf{D-MTL} replaces the deepest $T$ layers via a single
hyperparameter; \textbf{Rk-MTL} targets layers whose normalized effective rank falls
below $\tau$, guided by a one-time SVD pass. Both are architecture-agnostic,
differentiable, and require no specialized optimization. On ResNet-50/ImageNet-1K,
D-MTL reduces parameters by up to 29\% within 1.5~pp of baseline accuracy,
outperforming LR by 4--6~pp; Rk-MTL achieves up to 41.7\% latency reduction at
$\tau{=}0.88$. On ResNet-101/CIFAR-10, D-MTL achieves up to 30\% fewer parameters
while matching or improving accuracy. On YOLOv11x/DOTA-v1, D-MTL cuts parameters by
up to 20\%; Rk-MTL ($\tau{=}0.81$) achieves 28.2\% latency reduction. D-MTL is
recommended for depth-redundant architectures (ResNet-like); Rk-MTL is preferable for
architectures with irregular rank profiles (YOLO-like) or when a data-driven criterion
is desired. Future work will investigate hardware-aware kernel fusion and a unified
D-MTL\,+\,Rk-MTL two-criterion strategy.

\section*{Acknowledgment}
This work is based upon work supported by the National Science Foundation under Grant No.~2332744.
\bibliographystyle{IEEEtran}
\bibliography{reference}

\end{document}